\documentclass[conference]{IEEEtran}
\usepackage{times}
\usepackage[numbers]{natbib}
\usepackage{multicol}
\usepackage{graphicx,float,needspace}
\usepackage{amsmath,amssymb,array,booktabs,color}
\usepackage{colortbl}
\usepackage[bookmarks=true]{hyperref}

\hypersetup{
  pdftitle={PlanSpan: Learning Adaptive Execution Horizons for Vision-Language-Action Models},
  pdfkeywords={robot manipulation, vision-language-action models, reinforcement learning, action chunking}
}

\begin{document}
\title{PlanSpan: Learning Adaptive Execution Horizons\\for Vision-Language-Action Models}
\author{\IEEEauthorblockN{Aleksandar Krnjaic, Guodong Long, Dinh Dang Khoa Le and Dikai Liu}
\IEEEauthorblockA{Faculty of Engineering and Information Technology\\
University of Technology Sydney, Sydney, Australia\\
Corresponding author: aleks.krnjaic@student.uts.edu.au}}
\maketitle

\begin{abstract}
Vision--language--action (VLA) models have demonstrated strong performance in robotic manipulation, yet the conditions under which a given execution horizon maximises task success are an open research question. The execution horizon sets how many actions the robot takes before incorporating a new observation, resulting in a trade-off between timely corrections at short horizons and coordinated motion with less frequent inference at long horizons. State-of-the-art methods for adapting VLA execution horizons often use visual or motion cue heuristics derived from demonstrations to predict a horizon or trigger replanning during execution. We introduce PlanSpan, a horizon policy trained with reinforcement learning to select how many actions to execute from each sequence proposed by a frozen VLA. We formulate horizon selection as a Semi-Markov decision process in which each decision spans the execution of a selected action prefix. We train a lightweight horizon policy conditioned on the proposed action sequence, visual features and proprioceptive information to select an optimal execution horizon, using a single undiscounted terminal reward. We introduce the Horizon Wager, an analytically solvable task, and prove that a policy optimised for success alone outperforms the best fixed baseline while making fewer queries. Across two VLA backbones on 50 MetaWorld tasks, PlanSpan achieves a 7.9--10.5\% higher success rate with 71.4--74.1\% fewer VLA calls per episode than the most successful baseline for each backbone.\newline Project page: {\hypersetup{pdfborder={0 0 0}}\color[rgb]{0.06,0.30,0.69}\url{https://alek5k.github.io/plan_span/}}
\end{abstract}

\IEEEpeerreviewmaketitle

\section{Introduction}
A trained vision--language--action (VLA) model can succeed more often on the same manipulation tasks simply by changing how many actions the robot executes from each prediction. Learning when to request the next action chunk can deliver this gain whilst simultaneously reducing the number of model calls per episode. The prediction horizon specifies how many actions the model generates per query, while the execution horizon specifies how many the robot executes before querying again~\cite{zhao_learning_2023,physical2025pi05}. Longer execution horizons can preserve coordinated motion and reduce delays from synchronous inference, but their effect on success is less predictable~\cite{wang2026autohorizon,nie2026pace,zeng2026openloop}.

The best fixed horizon varies by task, and more frequent replanning can lower success~\cite{nie2026pace}. Adaptive methods often use cues from predicted motion or visual feedback to decide when to replan~\cite{nie2026pace,pan2026corrector}. Other approaches learn this decision from rollouts, using low-dimensional state observations~\cite{zhao2026dehp} or an explicit reward for query efficiency~\cite{xu2026continue}. We ask whether task success alone can teach a horizon policy when to requery a frozen VLA, using the visual features and proposed actions it already produces.

We hypothesise that (i) a learned horizon policy can match or exceed the success rate of the strongest baselines among fixed horizons and cue-based replanning methods while using significantly fewer VLA calls per episode, and (ii) task success alone provides a sufficient training signal to learn such a policy.

Our intuition is that when a fresh prediction is more likely to disrupt a successful action sequence than to correct a failing one, maximising task success can favour longer execution horizons even when VLA calls carry no penalty. We first examine this idea in the \emph{Horizon Wager}, a Bayesian decision problem in which a player chooses whether to follow an imperfect guide's initial advice or seek fresh advice halfway through a round. We show analytically that when a change in the environment is less likely than an error in fresh advice, retaining the initial plan both increases the probability of success and saves a query (Section~\ref{sec:upfront-toy}).

\begin{figure*}[t]
\centering
\includegraphics[width=\textwidth]{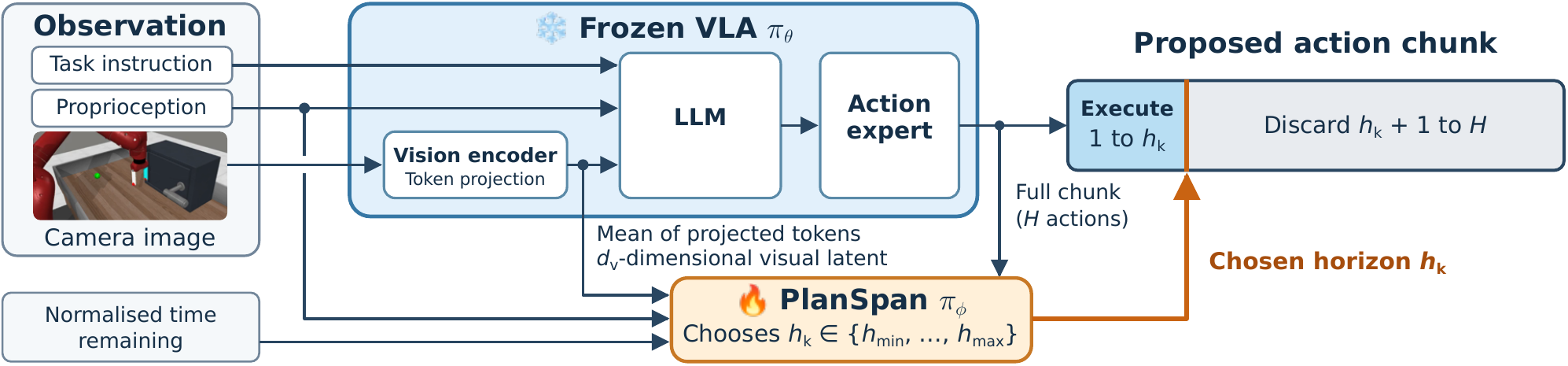}
\caption{At query $k$, the frozen VLA policy $\pi_\theta$ proposes a chunk of $H$ actions. The PlanSpan horizon policy $\pi_\phi$ is trained to select an execution horizon $h_k\in\{h_{\min},\ldots,h_{\max}\}$ using the mean of the VLA's projected image tokens, the full proposed action chunk, proprioception and the fraction of the episode remaining. The robot executes the first $h_k$ actions unless the episode ends earlier and queries the VLA again if the episode continues.}
\label{fig:planspan-controller}
\end{figure*}

In the Horizon Wager, the player knows the probability that the environment will change. In robotic manipulation, PlanSpan must infer from the current observation and the frozen VLA's proposed motion how long to continue before querying again (Fig.~\ref{fig:planspan-controller}). We train it online using terminal success or failure as its only reward.

We make three contributions:
\begin{enumerate}
\item We formulate execution horizon selection for a frozen VLA as a Semi-MDP and introduce PlanSpan, a horizon policy that selects an execution horizon for each VLA call using the VLA's visual features and action proposals.
\item We introduce the Horizon Wager, an analytically solvable Bayesian decision problem analogous to VLA horizon selection, and prove that the policy that maximises success outperforms the best fixed baseline while making 25\% fewer queries on average.
\item On all 50 MetaWorld tasks, PlanSpan achieves the highest overall success rate among the methods evaluated with each of two frozen backbones, $\pi_{0.5}$ and SmolVLA.
\end{enumerate}

\section{Related Work}
\subsection{Selecting horizons from motion cues and demonstrations}
PACE calibrates a threshold on predicted speed valleys using demonstrations~\cite{nie2026pace}. VLA-Corrector monitors visual features during execution. When they persistently diverge from their predicted evolution, it interrupts the chunk and uses the discrepancy to guide the next action prediction~\cite{pan2026corrector}. PlanSpan, like PACE, selects the execution horizon when the VLA proposes a chunk, before the robot executes any of its actions.

Other methods select prefixes from action-sample entropy~\cite{liang2026aac}, local flow uncertainty~\cite{benami2026duac}, or divergence in world-model predictions~\cite{li2026commit}. AutoHorizon uses self-attention among action tokens~\cite{wang2026autohorizon}, while Xu et al. use action-to-observation attention~\cite{xu2026knowing}.

Wen et al.~\cite{wen2026adaptive} use a shared visual encoder with separate heads for the action sequence and its execution length. DASH-ACT~\cite{cao2026dash} derives horizon labels from demonstrated motion and learns to execute 5, 10 or 20 actions. Its best fixed horizon selected in hindsight for each task slightly exceeded its adaptive selector on three LIBERO tasks in aggregate, illustrating the value of evaluating several fixed horizons.

\subsection{Learning when to query a frozen policy}
Dynamic Execution Horizon Prediction (DEHP) trains a PPO actor to choose a prefix of a frozen diffusion policy's proposal. Its actor observes the state and proposed chunk, while its critic observes the state alone. On FurnitureBench, DEHP's frozen backbone received privileged object states~\cite{zhao2026dehp}. DEHP discounts the next chunk-boundary value by $\gamma^h$ after $h$ steps. PlanSpan uses visual features without privileged simulator information and learns from an undiscounted terminal outcome. EQRL also learns from rollouts and jointly chooses the input latent, denoising budget and execution length~\cite{wang2026eqrl}.

The Bernoulli-Continuation Policy (BCP) uses visual and action features to decide whether to continue executing a proposal. BCP trains with GRPO and adds a query-efficiency term only to successful episodes, based on the number of VLA calls relative to a fixed-horizon reference~\cite{xu2026continue}. PlanSpan asks whether training on task success alone can also yield an efficient query schedule. At the time of evaluation, we could not locate a public BCP implementation or checkpoint for comparison.

\section{Methodology}

\subsection{Vision--language--action policies and action chunking}
A vision--language--action (VLA) policy learns from a dataset $\mathcal{D}=\{\tau_i\}_{i=1}^{N}$ of $N$ demonstration trajectories, where trajectory $i$ pairs an observation with a robot action at each of its $T_i$ environment steps,
\begin{equation}
\tau_i=\bigl((o_t^i,a_t^i)\bigr)_{t=0}^{T_i-1},
\qquad o_t^i=(\ell_i,y_t^i,p_t^i).
\end{equation}
At each step, $o_t^i$ combines the trajectory's language instruction $\ell_i$, the current camera image $y_t^i$ and the robot's proprioceptive observation $p_t^i$, while $a_t^i$ records the action taken in response.

Action chunking groups consecutive actions into a single prediction~\cite{zhao_learning_2023}. Let $H$ denote the prediction horizon and $W$ the observation horizon. The VLA policy $\pi_\theta(A_t\mid O_t)$ predicts $H$ actions $A_t=(a_t,\ldots,a_{t+H-1})$ given the most recent $W$ observations $O_t=(o_{t-W+1},\ldots,o_t)$.

\subsection{Execution horizons as a Semi-Markov decision process}
We model the choice of execution horizon as a Semi-Markov decision process (Semi-MDP)~\cite{sutton1999temporal}, in which one horizon decision can span several robot steps. We use $t$ to index individual robot steps and $k=0,1,\ldots$ to index horizon decisions, one per VLA call. The decision time $t_k$ is the number of robot steps elapsed by decision $k$, so $t_0=0$ and executing $d_k$ commands advances the clock to $t_{k+1}=t_k+d_k$. For example, if the robot executes 12 commands after its first query and the episode continues, the second query occurs at $t_1=12$. With a per-step discount $\gamma$ and discounted reward $r_k$ accumulated over those commands, the return satisfies $G_k=r_k+\gamma^{d_k}G_{k+1}$, with zero continuation return at termination.

At query time $t_k$, the pretrained VLA, with parameters $\theta$ frozen, proposes a chunk $\widehat{A}_k\sim\pi_\theta(\cdot\mid O_{t_k})$ containing $H$ commands. Given the chunk, visual features, proprioception and remaining time, the PlanSpan horizon policy $\pi_\phi$, parameterised by $\phi$, chooses the prefix length $h_k$, which serves as the Semi-MDP action. The robot executes the prefix in order and, if the episode continues, queries the VLA again from the resulting observation. In our experiments, both pre-trained VLAs, $\pi_{0.5}$ and SmolVLA, predict $H=50$ actions per query. The actor outputs one logit for each integer horizon from $h_{\min}=5$ to $h_{\max}=50$, defining a categorical distribution over 46 choices (Fig.~\ref{fig:planspan-controller}). During training, we sample $h_k\sim\pi_\phi(\cdot\mid x_k)$ given the policy input $x_k$. At evaluation, the horizon policy deterministically selects $h_k=\arg\max_{h\in\{5,\ldots,50\}}\pi_\phi(h\mid x_k)$.

The realised duration is $d_k=h_k$ unless the episode ends during the prefix, in which case $d_k<h_k$. Each decision contributes one transition and we use $\gamma=1$.

\subsection{Inputs to the horizon policy}
At decision $k$, the frozen VLA proposes an action chunk from the observation history $O_{t_k}$, and PlanSpan receives
\begin{equation}
x_k = \big(v_k,\, \widehat{A}_k,\, p_{t_k},\, c_k\big).
\end{equation}
The same VLA call supplies both the visual feature $v_k\in\mathbb{R}^{d_v}$, obtained by pooling the backbone's image tokens, and the proposal $\widehat{A}_k\in\mathbb{R}^{H\times d_a}$ (Fig.~\ref{fig:planspan-controller}). Here $d_v$ is the visual feature dimension, and each of the $H$ rows of the proposal contains one action of dimension $d_a$.

The horizon policy also receives the robot's current proprioception $p_{t_k}$ and episode context $c_k$, which includes the fraction of the step budget remaining, $(T_{\max}-t_k)/T_{\max}$, for an episode limit of $T_{\max}$. Learned projections of the visual feature, proposed actions and proprioception are concatenated with $c_k$ and supplied to both the actor and critic. The language instruction enters through the frozen VLA, which uses it to generate the proposed motion.

\subsection{Learning from episode outcomes}
Let $E_k$ denote termination during horizon decision $k$ and $S_k\in\{0,1\}$ indicate task success. We check for termination after every robot action and assign reward
\begin{equation}
r_k = \mathbf{1}\{E_k\}\,(2S_k-1).
\end{equation}
The indicator assigns zero reward to every intermediate decision, while $S_k$ determines whether the terminal decision receives $+1$ for success or $-1$ for failure or timeout.
With undiscounted return, $\mathbb{E}[\sum_k r_k]=2\Pr(\text{success})-1$, so the objective depends on the probability of success and carries no per-call penalty. PPO~\cite{schulman2017ppo} uses a learned value function to assign credit for the terminal outcome to the actor's sampled horizon choices.
On MetaWorld, we update the actor and critic jointly once per minibatch of 64 horizon decisions, for up to four epochs per rollout.
In the Horizon Wager (Section~\ref{sec:horizon-wager}), we derive the gain in success probability of the adaptive policy over the best fixed horizon in the game.

\section{The Horizon Wager}
\label{sec:horizon-wager}

\begin{figure}[!ht]
\centering
\includegraphics[width=\columnwidth]{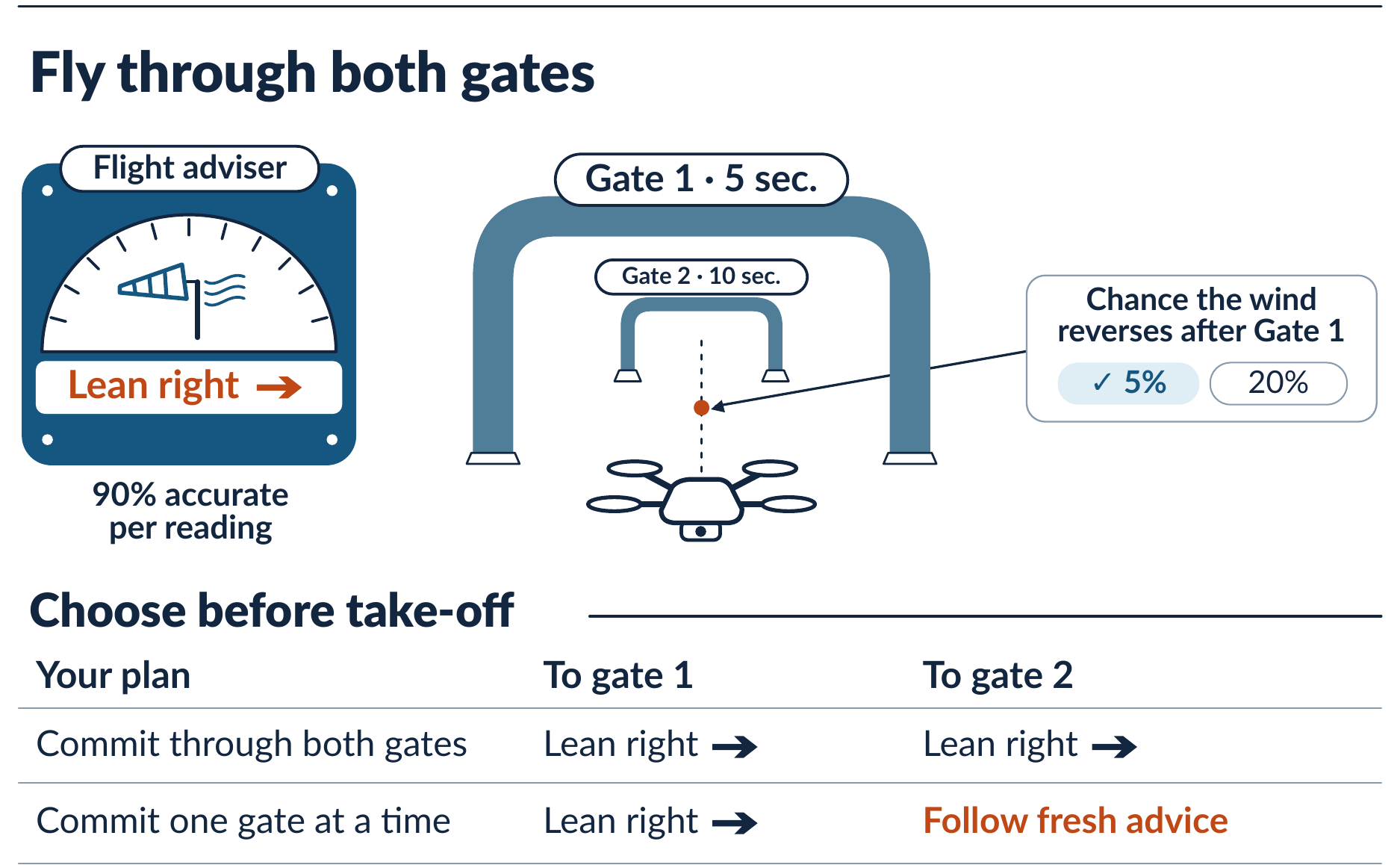}
\caption{The Horizon Wager as a drone flight. The adviser recommends which way to lean against the wind. Before take-off, the player commits to holding the first correction through both gates or querying the adviser again after Gate~1. Success requires the correct direction in both halves.}
\label{fig:toy-horizons}
\end{figure}

Why can a policy trained solely for task success learn to query less often? We introduce the \emph{Horizon Wager}, a Bayesian decision problem in which a player chooses how long to follow an imperfect guide's advice (Fig.~\ref{fig:toy-horizons}). A key advantage of this task is that the success probability of each horizon can be calculated analytically.

Each round is a 10-second flight with 1 action per second. The wind initially blows from either side with equal probability. The guide proposes a 10-step action chunk by repeating one action, for example \emph{lean right} at every step. To pass both gates, the drone must lean into the wind on both legs. The wind can reverse only at Gate~1, after step~5. At take-off, the player knows the reversal probability ($5\%$ or $20\%$) and commits to one of two schedules. The drone either follows the initial advice for all 10 steps or follows it for the first 5, queries again at Gate~1, and repeats the new recommendation for the final 5. Each recommendation is $90\%$ accurate, so fresh advice can correct for a reversal or introduce an error in steady wind.

\subsection{Proof that optimising for success favours fewer queries}
\label{sec:upfront-toy}

More generally, let $n$ be the episode length in steps and $m$ the only step after which the wind can reverse, with integers $1\le m<n$. At episode start, the horizon policy selects an initial horizon $h\in\{m,n\}$. For $h=n$, it follows the initial advice for all $n$ steps. For $h=m$, it follows that advice for $m$ steps, queries once more, and follows the new advice for the remaining $n-m$ steps. Let $Q$ be the round's reversal probability after step $m$ and $\rho\in(0,1)$ the guide's accuracy at each query. Conditional on $Q=q$, the guide's errors are independent across queries and independent of the reversal.

\textit{Proposition.} The full horizon $n$ strictly improves success over $m$ if and only if $q<1-\rho$. We represent the probability that a randomly drawn round satisfies this condition as $w=\Pr(Q<1-\rho)$. A success-maximising policy that chooses $m$ on ties saves $w$ queries per episode in expectation relative to always choosing $m$.

\textit{Proof.} Let $S$ denote episode success and $\Pr_h$ the probability under horizon $h$. Both choices require a correct first prediction. With $h=m$, the second prediction must also be correct, whether or not the wind reversed. With $h=n$, the original prediction must remain correct through the second block. Conditional independence therefore gives
\begin{align}
\Pr_m(S\mid Q=q) &= \rho^2,\\
\Pr_n(S\mid Q=q) &= \rho(1-q).
\end{align}
The gain from choosing $n$ is $\rho(1-\rho-q)$. Since $\rho>0$, the full horizon is strictly better for $q<1-\rho$, and the two horizons tie at equality. Expected terminal return is \mbox{$2\Pr(S)-1$}. By the law of total probability, choosing a horizon that maximises conditional success for each reversal probability also maximises this return.

Let $C$ count guide calls per round, including the initial call, and let $c_n$ and $c_m$ be the call counts for the long and short horizons. With ties resolved in favour of the short horizon, the optimal policy chooses the long horizon with probability $w$, giving
\begin{equation}
\mathbb{E}[C]=w c_n+(1-w)c_m, \qquad c_n\le\mathbb{E}[C]\le c_m.
\end{equation}
Here $c_n=1$ and $c_m=2$, so $\mathbb{E}[C]=2-w$ and the policy saves $w$ calls per round on average relative to the short horizon.

The guide's error probability is $1-\rho=0.10$. The optimal policy holds the initial correction for ten seconds when $Q=0.05$ and queries again after five seconds when $Q=0.20$. Since $\Pr(Q=0.05)=\Pr(Q=0.20)=1/2$, its overall success probability is
\begin{align*}
\Pr(S) &= \tfrac12\Pr_{10}(S\mid Q=0.05)+\tfrac12\Pr_5(S\mid Q=0.20)\\
       &= \tfrac12(0.855)+\tfrac12(0.810)=0.8325.
\end{align*}
Fixed-5 achieves $\Pr_5(S)=0.81$, while Fixed-10 achieves $\Pr_{10}(S)=(0.855+0.720)/2=0.7875$. The optimal policy averages $\mathbb{E}[C]=1.5$ calls per round, $25\%$ fewer than Fixed-5, even though its objective rewards only success.

\textit{We propose the following intuition:} \emph{When an event that shifts the dynamics of the environment (e.g.\ wind reversal) is less likely than an error in fresh advice, keeping the original plan improves success and saves a query.} The Horizon Wager illustrates when it is beneficial to continue a promising action chunk, and we propose that the same mechanism applies to VLA horizon selection. Given the current observation and proposed actions, a horizon policy can implicitly learn the likelihood of such a shift and select a longer horizon when it expects the plan to remain effective. On MetaWorld, PlanSpan achieves higher success with fewer calls than the strongest fixed-horizon baseline by success rate (Section~\ref{sec:results}).

\subsection{Learning the optimal horizon from terminal outcomes}

We test the prediction of Section~\ref{sec:upfront-toy} with $m=5$, $n=10$, predictor accuracy $\rho=0.90$, and two equally likely midpoint reversal probabilities, $5\%$ and $20\%$. The initial wind direction is sampled uniformly. The horizon policy observes only this probability and receives $+1$ for terminal success or $-1$ for failure. A tabular actor learns one logit per cue, initialised to give both horizons equal probability. For each training seed (42, 43 and 44), we train on 300 batches of 128 episodes with four PPO clipped-surrogate updates per batch and a value baseline for each cue.

Both baselines query the adviser at take-off. Fixed-5 queries again after five steps, while Fixed-10 follows the initial recommendation for the entire flight. At evaluation, we choose the learned policy's more probable horizon and compare it with both baselines on 200,000 episodes. Each comparison uses the same initial prediction, wind reversal outcome and potential midpoint prediction.

\begin{table}[!ht]
\centering
\caption{Horizon Wager success rates (SR, \%) and mean calls per episode. For the adaptive policy, analytical values describe the optimal rule and empirical values describe the rule learned by PPO, evaluated across 3 seeds and 200,000 episodes.}
\label{tab:toy-horizons}
\setlength{\tabcolsep}{2pt}
\begin{tabular*}{\columnwidth}{@{\extracolsep{\fill}}l*{2}{>{\color[gray]{0.40}}r}rrrr@{}}
\toprule
 & \multicolumn{4}{c}{Analytical} & \multicolumn{2}{c}{Empirical}\\
\cmidrule(lr){2-5}\cmidrule(lr){6-7}
Policy & SR$_{5\%}$ & SR$_{20\%}$ & SR & Calls & SR & Calls\\
\midrule
Fixed-5\hphantom{0} ($2\times{}5$ steps) & 81.00 & 81.00 & 81.00 & 2.000 & 81.09 & 2.000\\
Fixed-10 ($1\times{}10$ steps) & 85.50 & 72.00 & 78.75 & 1.000 & 78.90 & 1.000\\
Optimal / Learned & 85.50 & 81.00 & 83.25 & 1.500 & 83.30 & 1.499\\
\bottomrule
\end{tabular*}
\end{table}

The Horizon Wager illustrates hypothesis (i). The optimal adaptive policy achieves $83.25\%$ expected success, outperforming the best fixed baseline, Fixed-5 ($81.00\%$), while using $25\%$ fewer calls. In support of hypothesis (ii), PPO recovered this optimal rule from terminal success or failure alone in all three training seeds, selecting ten steps at $5\%$ reversal risk and five steps at $20\%$ risk. In evaluation, PPO achieved $83.30\%$ success with 1.499 calls per episode, compared with $81.09\%$ success for Fixed-5 and $78.90\%$ for Fixed-10 (Table~\ref{tab:toy-horizons}).

\section{Experimental Setup}

\subsection{MetaWorld}

We evaluate nine methods on all 50 MetaWorld tasks~\cite{yu2019metaworld} with $\pi_{0.5}$~\cite{physical2025pi05} and SmolVLA~\cite{shukor2025smolvla}, using one frozen MetaWorld checkpoint per backbone. Four fixed horizons (5, 10, 25 and 50) span frequent feedback through execution of the full chunk. Like PlanSpan, PACE~\cite{nie2026pace} looks ahead along each proposed chunk to select a task-specific horizon. We also test an alternative, PACE ($\Delta$-action), which detects dips in the magnitude of the difference between consecutive XYZ displacement commands rather than in predicted speed. VLA-Corrector~\cite{pan2026corrector} interrupts execution when observed visual features diverge from its predictions. We test execution caps of 10 and 50 with its prediction window fixed at ten steps.

We train a separate horizon policy for each combination of MetaWorld task and VLA backbone using proximal policy optimisation (PPO)~\cite{schulman2017ppo}. Each rollout collects 512 horizon decisions per environment across eight environments. We set the discount factor $\gamma=1$ and the generalised advantage estimation parameter $\lambda=1$ so that intermediate decisions do not attenuate the terminal success or failure signal. We target 15,000 training episodes per horizon policy. Table~\ref{tab:planspan-ppo} lists the hyperparameters. For each MetaWorld task, we evaluate the final checkpoint and all eight baselines on the same 200 episode seeds. Pan et al.~\cite{pan2026corrector} report 20 evaluation episodes per MetaWorld task unless otherwise specified.

\subsection{Evaluation Metrics}

We report success rate and mean VLA calls per episode ($N_{\mathrm{VLA}}$), including the initial call and all failed episodes. This count corresponds to $C$ in the Horizon Wager. Each MetaWorld task contributes equally. Early termination can reduce the number of calls even under a fixed horizon.

\begin{table}[H]
\centering
\caption{MetaWorld success rate (SR, \%) and mean VLA calls per episode ($N_{\mathrm{VLA}}$) across 50 tasks. Methods share a frozen checkpoint within each backbone. All methods use the same 200 starts per task.}
\label{tab:matched}
\begin{tabular*}{\columnwidth}{@{\extracolsep{\fill}}lrrrr@{}}
\toprule
 & \multicolumn{2}{c}{$\pi_{0.5}$} & \multicolumn{2}{c}{SmolVLA} \\
\cmidrule(lr){2-3}\cmidrule(lr){4-5}
Method & SR (\%)\,$\uparrow$ & $N_{\mathrm{VLA}}\!\downarrow$ & SR (\%)\,$\uparrow$ & $N_{\mathrm{VLA}}\!\downarrow$ \\
\midrule
Fixed ($h=5$) & 67.64 & 30.12 & 66.42 & 30.58 \\
Fixed ($h=10$) & 64.48 & 15.94 & 65.22 & 15.66 \\
Fixed ($h=25$) & 61.22 & 6.80 & 59.14 & 6.96 \\
Fixed ($h=50$) & 56.56 & 3.70 & 50.96 & 3.95 \\
VLA-Corrector (cap 10) & 64.42 & 18.41 & 66.10 & 17.80 \\
VLA-Corrector (cap 50) & 58.51 & 6.88 & 53.72 & 7.36 \\
PACE & 60.40 & 6.85 & 55.80 & 7.01 \\
PACE ($\Delta$-action) & 67.75 & 26.91 & 66.30 & 28.82 \\
PlanSpan (ours) & \textbf{73.11} & 7.71 & \textbf{73.40} & 7.91 \\
\bottomrule
\end{tabular*}
\end{table}

\section{Results}
\label{sec:results}

Across the two backbones, PlanSpan improved success rate by 7.9--10.5\% and reduced mean VLA calls per episode by 71.4--74.1\% relative to the strongest baseline by success rate (Table~\ref{tab:matched}). Appendix~\ref{app:successful-calls} compares VLA calls on shared successful starts for both backbones. Training on terminal outcomes alone yielded these gains on both backbones, supporting hypotheses (i) and (ii).

The gains varied by task. With $\pi_{0.5}$, even choosing the best fixed horizon per task in hindsight yielded $70.53\%$ success, compared with $73.11\%$ for PlanSpan. Relative to fixed-5, success rose from $49.5\%$ to $83.5\%$ on lever pulling and from $74.5\%$ to $95.5\%$ on door locking, with 34.13 and 23.96 fewer calls per episode, respectively. With SmolVLA, the largest gains occurred on the five Very Hard tasks, where PlanSpan achieved $52.80\%$ success, compared with $37.30\%$ for the next-best baseline.

VLA-Corrector achieved a higher success rate than the corresponding fixed horizon in three of four comparisons (Table~\ref{tab:matched}). At a 50-step cap, it improved on fixed-50 by 1.95 percentage points with $\pi_{0.5}$ and 2.76 points with SmolVLA. At a 10-step cap, success was 0.06 points lower than fixed-10 with $\pi_{0.5}$ and 0.88 points higher with SmolVLA.

At the time of evaluation, we did not have access to the fine-tuned MetaWorld checkpoints used by Pan et al.~\cite{pan2026corrector}. We therefore evaluated all methods using a common publicly available checkpoint for each backbone. We give each of the 50 tasks equal weight in Table~\ref{tab:matched}, whereas Pan et al.~\cite{pan2026corrector} give each difficulty group equal weight. Appendix~\ref{app:metaworld-averages} reports results under both averaging schemes.

Our MetaWorld evaluation favoured the shortest fixed horizon tested ($h=5$) on both backbones. With $\pi_{0.5}$, $h=5$ outperformed $h=25$ by 6.42 points and standard PACE by 7.24 points. With SmolVLA, the corresponding margins were 7.28 and 10.62 points. Because PACE executes the full chunk when it detects no pronounced dip in speed, we hypothesise that it is more effective in settings that favour longer execution horizons.

In their simulation experiments, Nie et al.~\cite{nie2026pace} fine-tuned $\pi_{0.5}$ separately for each task. We used one frozen VLA checkpoint per backbone across all 50 MetaWorld tasks. If task-specific fine-tuning makes dips in predicted speed coincide more reliably with grasps and releases, PACE may identify better times to replan. Our experiments do not isolate this effect.

\section{Limitations}
Our evaluation covers two VLA backbones on one simulated manipulation benchmark. PlanSpan requires online rollouts for each task. Off-policy methods such as SERL~\cite{luo2024serl} or BRO~\cite{nauman2024bro} could improve sample efficiency by reusing transitions. A shared horizon policy could also reuse experience across tasks, although learning task-specific horizon preferences may require a larger model and increase per-query inference cost. We leave the evaluation of off-policy training and shared horizon policies to future work.

\section{Conclusion}
We introduced PlanSpan, a horizon policy that learns from task outcomes alone how much of each action chunk to execute before requerying a frozen VLA to optimise task success and reduce VLA calls. We also introduce the Horizon Wager, a Bayesian decision problem in which we prove that maximising success alone can yield a policy that outperforms the best fixed horizon while making fewer queries on average. Across both $\pi_{0.5}$ and SmolVLA backbones on the MetaWorld benchmark, PlanSpan improved success rate by 7.9--10.5\% while using 71.4--74.1\% fewer VLA calls per episode than the strongest baseline by success rate.

\onecolumn
\appendices
\noindent\begin{minipage}[t]{0.48\textwidth}
\section{VLA calls on successful MetaWorld episodes}
\label{app:successful-calls}

To avoid potential bias from unsuccessful episodes that run to the step limit, we exclude an episode from the mean call count if any of the nine methods fails. For each backbone, we match the 10,000 episodes by task and seed and give each retained episode equal weight (Table~\ref{tab:common-success}).

\begin{table}[H]
\centering
\caption{MetaWorld success rate (SR) over all 10,000 episodes per backbone and mean VLA calls ($N_{\mathrm{VLA}}$) on shared successes (4,336 for $\pi_{0.5}$ and 3,777 for SmolVLA).}
\label{tab:common-success}
\setlength{\tabcolsep}{3pt}
\begin{tabular*}{\linewidth}{@{\extracolsep{\fill}}lrrrr@{}}
\toprule
 & \multicolumn{2}{c}{$\pi_{0.5}$} & \multicolumn{2}{c}{SmolVLA} \\
\cmidrule(lr){2-3}\cmidrule(lr){4-5}
Method & SR (\%)\,$\uparrow$ & $N_{\mathrm{VLA}}\!\downarrow$ & SR (\%)\,$\uparrow$ & $N_{\mathrm{VLA}}\!\downarrow$ \\
\midrule
Fixed ($h=5$) & 67.64 & 13.56 & 66.42 & 13.22 \\
Fixed ($h=10$) & 64.48 & 7.03 & 65.22 & 6.73 \\
Fixed ($h=25$) & 61.22 & 3.07 & 59.14 & 3.03 \\
Fixed ($h=50$) & 56.56 & 1.77 & 50.96 & 1.79 \\
VLA-Corrector (cap 10) & 64.42 & 7.63 & 66.10 & 7.03 \\
VLA-Corrector (cap 50) & 58.51 & 2.55 & 53.72 & 2.28 \\
PACE & 60.40 & 3.18 & 55.80 & 2.87 \\
PACE ($\Delta$-action) & 67.75 & 11.85 & 66.30 & 12.44 \\
PlanSpan (ours) & \textbf{73.11} & 3.73 & \textbf{73.40} & 4.09 \\
\bottomrule
\end{tabular*}
\end{table}

\end{minipage}\hfill
\begin{minipage}[t]{0.48\textwidth}
\section{Hyperparameters}
\label{app:ppo-settings}
\begin{table}[H]
\centering
\caption{Hyperparameters for the MetaWorld PlanSpan specialists with frozen $\pi_{0.5}$ and SmolVLA backbones. Rollout length counts horizon decisions.}
\label{tab:planspan-ppo}
\begin{tabular}{@{}lr@{}}
\toprule
Hyperparameter & Value \\
\midrule
Training seed & 42 \\
Target episodes per task and backbone & 15,000 \\
Parallel environments per specialist & 8 \\
Decisions per environment per rollout & 512 \\
Total decisions per rollout & 4,096 \\
Minibatch size / epochs per rollout & 64 / 4 \\
Learning rate & $3\times10^{-4}$ \\
PPO clip range & 0.2 \\
Discount factor $\gamma$ / GAE parameter $\lambda$ & 1 / 1 \\
Entropy coefficient / value loss coefficient & 0.001 / 0.5 \\
Max. gradient norm / target KL & 0.5 / 0.02 \\
Actor and critic hidden widths (each) & 128, 64 \\
Initial horizon distribution & Uniform on $\{5,\ldots,50\}$ \\
\bottomrule
\end{tabular}
\end{table}

\end{minipage}
\par\vspace{0.6\baselineskip}

\section{MetaWorld results by difficulty}
\label{app:metaworld-averages}
Table~\ref{tab:metaworld-averages} summarises the same 200 episodes per task as Table~\ref{tab:matched}. The \emph{Task-Average} gives each of the 50 tasks equal weight. The \emph{Difficulty-Average} first averages tasks within each group, then gives each group equal weight, following Pan et al.~\cite{pan2026corrector}. The 28 Easy tasks therefore contribute 56\% of the Task-Average and 25\% of the Difficulty-Average.

\begin{table}[H]
\centering
\caption{MetaWorld success rate (SR, \%) and mean VLA calls per episode ($N_{\mathrm{VLA}}$). Parentheses give the number of tasks in each difficulty group. Bold marks the highest success rate in each column for each backbone.}
\label{tab:metaworld-averages}
\small
\setlength{\tabcolsep}{2.5pt}
\renewcommand{\arraystretch}{1.18}
\begin{tabular*}{\textwidth}{@{\extracolsep{\fill}}l*{6}{rr}@{}}
\toprule
 & \multicolumn{2}{c}{Easy (28)} & \multicolumn{2}{c}{Medium (11)} & \multicolumn{2}{c}{Hard (6)} & \multicolumn{2}{c}{Very Hard (5)} & \multicolumn{2}{c}{Task-Average} & \multicolumn{2}{c}{Difficulty-Average}\\
\cmidrule(lr){2-3}\cmidrule(lr){4-5}\cmidrule(lr){6-7}\cmidrule(lr){8-9}\cmidrule(lr){10-11}\cmidrule(lr){12-13}
Method & SR\,$\uparrow$ & $N_{\mathrm{VLA}}\!\downarrow$ & SR\,$\uparrow$ & $N_{\mathrm{VLA}}\!\downarrow$ & SR\,$\uparrow$ & $N_{\mathrm{VLA}}\!\downarrow$ & SR\,$\uparrow$ & $N_{\mathrm{VLA}}\!\downarrow$ & SR\,$\uparrow$ & $N_{\mathrm{VLA}}\!\downarrow$ & SR\,$\uparrow$ & $N_{\mathrm{VLA}}\!\downarrow$ \\
\midrule
\multicolumn{13}{@{}l}{\textit{Backbone\quad $\pi_{0.5}$}} \\
Fixed-5 & 82.30 & 22.21 & 46.95 & 40.61 & 60.08 & 35.88 & 40.10 & 44.38 & 67.64 & 30.12 & 57.36 & 35.77 \\
Fixed-10 & 78.75 & 12.15 & 46.91 & 20.40 & 54.83 & 19.21 & 34.80 & 23.37 & 64.48 & 15.94 & 53.82 & 18.78 \\
Fixed-25 & 75.43 & 5.37 & 46.32 & 8.28 & 46.25 & 8.44 & 32.40 & 9.61 & 61.22 & 6.80 & 50.10 & 7.93 \\
Fixed-50 & 70.54 & 3.02 & 44.32 & 4.33 & 31.92 & 4.83 & 34.80 & 4.76 & 56.56 & 3.70 & 45.39 & 4.24 \\
VLA-Corrector (cap 10) & 78.75 & 13.80 & 46.82 & 24.04 & 54.25 & 22.56 & 35.10 & 26.83 & 64.42 & 18.41 & 53.73 & 21.81 \\
VLA-Corrector (cap 50) & 73.20 & 5.19 & 44.86 & 9.15 & 33.17 & 9.07 & 36.70 & 8.77 & 58.51 & 6.88 & 46.98 & 8.04 \\
PACE & 74.98 & 5.17 & 46.73 & 8.92 & 38.25 & 7.77 & 35.40 & 10.61 & 60.40 & 6.85 & 48.84 & 8.12 \\
PACE ($\Delta$-action) & 81.55 & 19.12 & 49.91 & 37.52 & 60.08 & 31.02 & 38.90 & 42.30 & 67.75 & 26.91 & 57.61 & 32.49 \\
PlanSpan (ours) & \textbf{86.82} & 6.73 & \textbf{57.00} & 9.37 & \textbf{62.50} & 7.59 & \textbf{44.50} & 9.70 & \textbf{73.11} & 7.71 & \textbf{62.71} & 8.35 \\
\midrule
\multicolumn{13}{@{}l}{\textit{Backbone\quad SmolVLA}} \\
Fixed-5 & 83.13 & 22.12 & 49.05 & 39.88 & 44.58 & 40.66 & 37.30 & 45.39 & 66.42 & 30.58 & 53.51 & 37.01 \\
Fixed-10 & 80.84 & 11.76 & 52.45 & 19.27 & 39.42 & 21.33 & 36.80 & 22.72 & 65.22 & 15.66 & 52.38 & 18.77 \\
Fixed-25 & 74.09 & 5.50 & 47.50 & 8.24 & 38.75 & 8.75 & 25.50 & 10.20 & 59.14 & 6.96 & 46.46 & 8.17 \\
Fixed-50 & 63.79 & 3.34 & 43.68 & 4.36 & 28.08 & 4.95 & 22.60 & 5.29 & 50.96 & 3.95 & 39.54 & 4.48 \\
VLA-Corrector (cap 10) & 82.43 & 12.78 & 51.95 & 22.55 & 40.42 & 24.42 & 36.60 & 27.49 & 66.10 & 17.80 & 52.85 & 21.81 \\
VLA-Corrector (cap 50) & 68.23 & 5.37 & 43.45 & 8.75 & 30.67 & 9.61 & 22.70 & 12.70 & 53.72 & 7.36 & 41.26 & 9.11 \\
PACE & 69.20 & 5.27 & 46.14 & 8.39 & 36.50 & 8.56 & 25.20 & 11.86 & 55.80 & 7.01 & 44.26 & 8.52 \\
PACE ($\Delta$-action) & 83.20 & 20.62 & 49.50 & 38.57 & 42.42 & 36.74 & 37.30 & 43.78 & 66.30 & 28.82 & 53.10 & 34.93 \\
PlanSpan (ours) & \textbf{87.09} & 6.75 & \textbf{58.05} & 9.72 & \textbf{54.83} & 9.09 & \textbf{52.80} & 9.04 & \textbf{73.40} & 7.91 & \textbf{63.19} & 8.65 \\
\bottomrule
\end{tabular*}
\end{table}

\clearpage
\begin{thebibliography}{21}
\providecommand{\natexlab}[1]{#1}
\providecommand{\url}[1]{\texttt{#1}}
\expandafter\ifx\csname urlstyle\endcsname\relax
  \providecommand{\doi}[1]{doi: #1}\else
  \providecommand{\doi}{doi: \begingroup \urlstyle{rm}\Url}\fi

\bibitem[Ben-Ami et~al.(2026)Ben-Ami, Netzer, Keren, and
  Diamant]{benami2026duac}
Idan Ben-Ami, Arnon Netzer, Sarah Keren, and Idit Diamant.
\newblock {Adaptive Action Horizon Selection via Flow-Field Uncertainty}.
\newblock \emph{\href{https://arxiv.org/abs/2611.24178}{arXiv:2611.24178}},
  2026.

\bibitem[Black et~al.(2025)Black, Brown, Darpinian, Dhabalia, Driess, Esmail,
  Equi, Finn, Fusai, Galliker, Ghosh, Groom, Hausman, Ichter, Jakubczak, Jones,
  Ke, LeBlanc, Levine, Li-Bell, Mothukuri, Nair, Pertsch, Ren, Shi, Smith,
  Springenberg, Stachowicz, Tanner, Vuong, Walke, Walling, Wang, Yu, and
  Zhilinsky]{physical2025pi05}
Kevin Black, Noah Brown, James Darpinian, Karan Dhabalia, Danny Driess, Adnan
  Esmail, Michael~Robert Equi, Chelsea Finn, Niccolo Fusai, Manuel~Y. Galliker,
  Dibya Ghosh, Lachy Groom, Karol Hausman, Brian Ichter, Szymon Jakubczak, Tim
  Jones, Liyiming Ke, Devin LeBlanc, Sergey Levine, Adrian Li-Bell, Mohith
  Mothukuri, Suraj Nair, Karl Pertsch, Allen~Z. Ren, Lucy~Xiaoyang Shi, Laura
  Smith, Jost~Tobias Springenberg, Kyle Stachowicz, James Tanner, Quan Vuong,
  Homer Walke, Anna Walling, Haohuan Wang, Lili Yu, and Ury Zhilinsky.
\newblock {$\pi_{0.5}$}: a vision-language-action model with open-world
  generalization.
\newblock In
  \emph{\href{https://proceedings.mlr.press/v305/black25a.html}{CoRL}}, volume
  305, pages 17--40, 2025.

\bibitem[Cao et~al.(2026)Cao, Yin, and Huang]{cao2026dash}
Yibo Cao, Zijun Yin, and Jiahong Huang.
\newblock {\href{https://doi.org/10.3390/s26227239}{{DASH-ACT:
  Demonstration-Adaptive Step-Horizon Action Chunking for Manipulation}}}.
\newblock \emph{Sensors}, 26\penalty0 (22):\penalty0 7239, 2026.

\bibitem[Li et~al.(2026)Li, Wang, Huang, Yang, Sheng, Shi, Xu, Zhou, Li, Lu,
  and Zheng]{li2026commit}
Yuyan Li, Yujia Wang, Yusong Huang, Junjie Yang, Yanggang Sheng, Ziyi Shi,
  Wenpeng Xu, Xiaoyang Zhou, Haoang Li, Hongliang Lu, and Xinhu Zheng.
\newblock {Commit While Futures Agree: Consequence-Aware Adaptive Action
  Chunking for Robot Manipulation}.
\newblock \emph{\href{https://arxiv.org/abs/2610.07949}{arXiv:2610.07949}},
  2026.

\bibitem[Liang et~al.(2026)Liang, Wang, Wang, Wang, Peng, Chen, Chua, and
  Vadakkepat]{liang2026aac}
Yuanchang Liang, Xiaobo Wang, Kai Wang, Shuo Wang, Xiaojiang Peng, Haoyu Chen,
  David Kim~Huat Chua, and Prahlad Vadakkepat.
\newblock Adaptive action chunking at inference-time for vision-language-action
  models.
\newblock In
  \emph{\href{https://openaccess.thecvf.com/content/CVPR2026/html/Liang_Adaptive_Action_Chunking_at_Inference-time_for_Vision-Language-Action_Models_CVPR_2026_paper.html}{CVPR}},
  pages 20802--20811, 2026.

\bibitem[Luo et~al.(2024)Luo, Hu, Xu, Tan, Berg, Sharma, Schaal, Finn, Gupta,
  and Levine]{luo2024serl}
Jianlan Luo, Zheyuan Hu, Charles Xu, You~Liang Tan, Jacob Berg, Archit Sharma,
  Stefan Schaal, Chelsea Finn, Abhishek Gupta, and Sergey Levine.
\newblock {SERL}: A software suite for sample-efficient robotic reinforcement
  learning.
\newblock In
  \emph{\href{https://doi.org/10.1109/ICRA57147.2024.10610040}{ICRA}}, pages
  16961--16969, 2024.

\bibitem[Nauman et~al.(2024)Nauman, Ostaszewski, Jankowski, Mi{\l}o{\'s}, and
  Cygan]{nauman2024bro}
Michal Nauman, Mateusz Ostaszewski, Krzysztof Jankowski, Piotr Mi{\l}o{\'s},
  and Marek Cygan.
\newblock {Bigger, Regularized, Optimistic}: Scaling for compute and sample
  efficient continuous control.
\newblock In \emph{Advances in Neural Information Processing Systems},
  volume~37, 2024.
\newblock \doi{10.52202/079017-3592}.

\bibitem[Nie et~al.(2026)Nie, Li, Liu, Lao, Zhang, Zhang, and
  Huang]{nie2026pace}
Junnan Nie, Jiayi Li, Chenghao Liu, Junyi Lao, Jiachen Zhang, Tianle Zhang, and
  Songfang Huang.
\newblock {PACE}: Phase-aware chunk execution for robot policies with action
  chunking.
\newblock In
  \emph{\href{https://neurips.cc/virtual/2026/loc/sydney/poster/149859}{NeurIPS}},
  2026.

\bibitem[Pan et~al.(2026)Pan, Pan, Lu, Huang, Zhang, Huang, Li, Zhang, Shen,
  Zhang, and Zhang]{pan2026corrector}
Yi~Pan, Miao Pan, Qi~Lu, Jiaming Huang, Man Zhang, Siteng Huang, Xin Li, Jie
  Zhang, Yongliang Shen, Xuhong Zhang, and Wenqi Zhang.
\newblock {VLA-Corrector}: Lightweight detect-and-correct inference for
  adaptive action horizon.
\newblock In
  \emph{\href{https://neurips.cc/virtual/2026/loc/sydney/poster/149247}{NeurIPS}},
  2026.

\bibitem[Schulman et~al.(2017)Schulman, Wolski, Dhariwal, Radford, and
  Klimov]{schulman2017ppo}
John Schulman, Filip Wolski, Prafulla Dhariwal, Alec Radford, and Oleg Klimov.
\newblock Proximal policy optimization algorithms.
\newblock \emph{\href{https://arxiv.org/abs/1707.06347}{arXiv:1707.06347}},
  2017.

\bibitem[Shukor et~al.(2025)Shukor, Aubakirova, Capuano, Kooijmans, Palma,
  Zouitine, Aractingi, Pascal, Russi, Marafioti, Alibert, Cord, Wolf, and
  Cadene]{shukor2025smolvla}
Mustafa Shukor, Dana Aubakirova, Francesco Capuano, Pepijn Kooijmans, Steven
  Palma, Adil Zouitine, Michel Aractingi, Caroline Pascal, Martino Russi,
  Andres Marafioti, Simon Alibert, Matthieu Cord, Thomas Wolf, and Remi Cadene.
\newblock {SmolVLA}: A vision-language-action model for affordable and
  efficient robotics.
\newblock \emph{arXiv preprint arXiv:2506.01844}, 2025.

\bibitem[Sutton et~al.(1999)Sutton, Precup, and Singh]{sutton1999temporal}
Richard~S. Sutton, Doina Precup, and Satinder Singh.
\newblock \href{https://doi.org/10.1016/S0004-3702(99)00052-1}{Between {MDPs}
  and semi-{MDPs}: A framework for temporal abstraction in reinforcement
  learning}.
\newblock \emph{Artificial Intelligence}, 112\penalty0 (1--2):\penalty0
  181--211, 1999.

\bibitem[Wang et~al.(2026{\natexlab{a}})Wang, Tan, Li, Luo, Yao, Yan, Yang,
  Feng, Cai, Wang, Mai, Zhao, Han, and Li]{wang2026eqrl}
Ge~Wang, Xinyu Tan, Xiang Li, Man Luo, Chengsi Yao, Shenhao Yan, Jiahao Yang,
  Fan Feng, Honghao Cai, Xiangyuan Wang, Zhixin Mai, Yiming Zhao, Yatong Han,
  and Zhen Li.
\newblock {Elastic Queries Reinforcement Learning: Self-Aware Policy Execution
  for VLA Models}.
\newblock \emph{\href{https://arxiv.org/abs/2606.14375}{arXiv:2606.14375}},
  2026{\natexlab{a}}.

\bibitem[Wang et~al.(2026{\natexlab{b}})Wang, Zhang, Yan, Kompella, and
  Liu]{wang2026autohorizon}
Haoxuan Wang, Gengyu Zhang, Yan Yan, Ramana~Rao Kompella, and Gaowen Liu.
\newblock {VLA} knows its limits: Adaptive execution horizons for robot
  policies.
\newblock In \emph{\href{https://doi.org/10.1007/978-3-032-37196-6_33}{ECCV}},
  pages 607--623, 2026{\natexlab{b}}.

\bibitem[Wen et~al.(2026)Wen, Zhu, Zhang, Xia, Gao, and Li]{wen2026adaptive}
Qingpeng Wen, Haomin Zhu, Yuepeng Zhang, Linzhong Xia, Bo~Gao, and Zhuozhen Li.
\newblock {\href{https://doi.org/10.3390/biomimetics11050316}{{Adaptive Action
  Chunking for Robotic Imitation Learning}}}.
\newblock \emph{Biomimetics}, 11\penalty0 (5):\penalty0 316, 2026.

\bibitem[Xu et~al.(2026{\natexlab{a}})Xu, Shan, Dai, Wang, and
  Yu]{xu2026knowing}
Runze Xu, Xiaolong Shan, Shuang Dai, Yu~Wang, and Jincheng Yu.
\newblock {Knowing When to Stop: Adaptive Action Chunking via Internal
  Cross-Attention Dynamics in VLAs}.
\newblock \emph{\href{https://arxiv.org/abs/2609.00908}{arXiv:2609.00908}},
  2026{\natexlab{a}}.

\bibitem[Xu et~al.(2026{\natexlab{b}})Xu, Liu, Luo, Liang, Yao, Mei, Cao, Cao,
  Zhang, Yang, and Guo]{xu2026continue}
Weichen Xu, Zhenhua Liu, Lin Luo, Yaobo Liang, Chengtang Yao, Qingyu Mei, Jian
  Cao, Xixin Cao, Xingyi Zhang, Jiaolong Yang, and Baining Guo.
\newblock Continue or replan? bernoulli-continuation policy learning for
  adaptive horizon execution.
\newblock \emph{\href{https://arxiv.org/abs/2608.03483}{arXiv:2608.03483}},
  2026{\natexlab{b}}.

\bibitem[Yu et~al.(2020)Yu, Quillen, He, Julian, Hausman, Finn, and
  Levine]{yu2019metaworld}
Tianhe Yu, Deirdre Quillen, Zhanpeng He, Ryan Julian, Karol Hausman, Chelsea
  Finn, and Sergey Levine.
\newblock {Meta-World}: A benchmark and evaluation for multi-task and meta
  reinforcement learning.
\newblock In \emph{\href{https://proceedings.mlr.press/v100/yu20a.html}{CoRL}},
  volume 100, pages 1094--1100, 2020.

\bibitem[Zeng et~al.(2026)Zeng, Agarwal, Bati, Lee, Ancha, and
  Tedrake]{zeng2026openloop}
Michael Zeng, Abhinav Agarwal, Ajay Bati, Brian Lee, Siddharth Ancha, and Russ
  Tedrake.
\newblock {Revisiting Open-Loop Execution in Robotics: Toward Reactive,
  Higher-Performing Policies}.
\newblock \emph{\href{https://arxiv.org/abs/2608.15938}{arXiv:2608.15938}},
  2026.

\bibitem[Zhao et~al.(2023)Zhao, Kumar, Levine, and Finn]{zhao_learning_2023}
Tony~Z. Zhao, Vikash Kumar, Sergey Levine, and Chelsea Finn.
\newblock \href{https://www.roboticsproceedings.org/rss19/p016.html}{Learning
  {{Fine-Grained Bimanual Manipulation}} with {{Low-Cost Hardware}}}.
\newblock In \emph{RSS}, 2023.

\bibitem[Zhao et~al.(2026)Zhao, Bogdanovic, Sohal, Tao, Darvish, Aspuru-Guzik,
  Shkurti, and Garg]{zhao2026dehp}
Yuchi Zhao, Miroslav Bogdanovic, Arjun Sohal, Liyu Tao, Kourosh Darvish,
  Al{\'a}n Aspuru-Guzik, Florian Shkurti, and Animesh Garg.
\newblock {Dynamic Execution Horizon Prediction for Chunk-based Robot
  Policies}.
\newblock \emph{\href{https://arxiv.org/abs/2606.11408}{arXiv:2606.11408}},
  2026.

\end{thebibliography}
\end{document}